%% file: main.tex
\RequirePackage{fix-cm}
\documentclass[]{style}
\input{resources/packages}
\usepackage{lmodern}

\input{paper_macros}
\makeatletter
\fancypagestyle{firststyle}{\fancyhead[L]{}\fancyhead[R]{}}
\patchcmd{\@toptitlebar}{\vskip 6mm}{%
  \vbox to 0pt{\vss\hbox{\includegraphics[width=35mm]{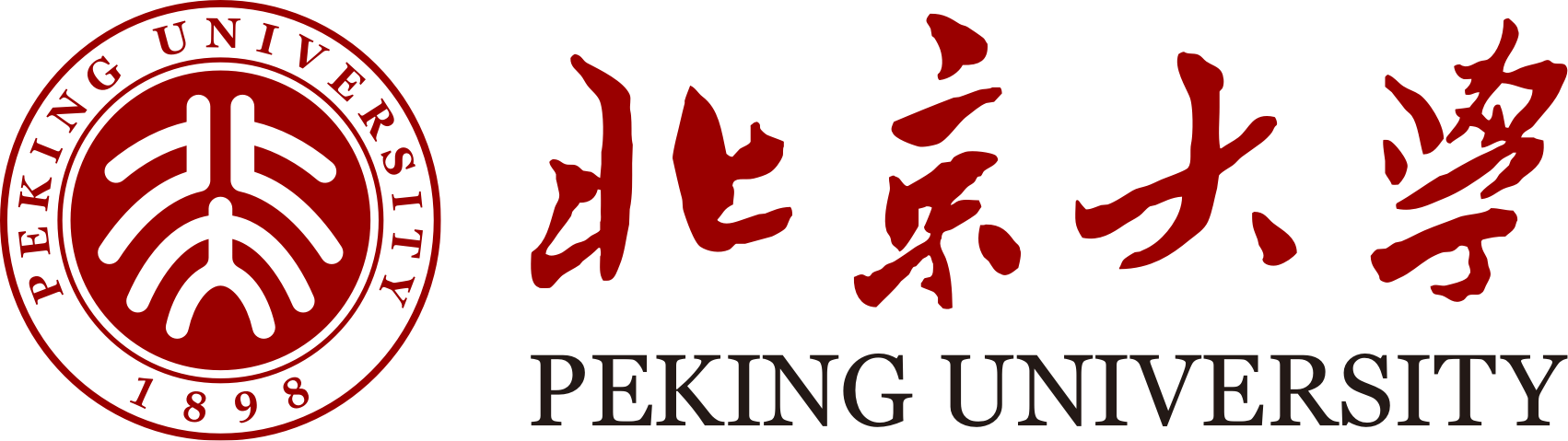}}\kern\dimexpr2.5pt+.6mm\relax}%
  \nointerlineskip
  \vskip 6mm
}{}{\PackageError{reembody}{Could not position the PKU logo}{Check the title-rule hook.}}
\makeatother

\titleformat*{\paragraph}{\bfseries}

\title{\titlebrand: Cross-Embodiment Robot Learning via Zero-Shot Data Transfer}
\renewcommand{\authorfont}{\fontsize{11}{12.5}\selectfont}
\author[1]{\href{https://openreview.net/profile?id=~Yichen_Liu17}{Yichen Liu}}
\author[1]{\href{https://openreview.net/profile?id=~Guodong_Lv1}{Guodong Lv}}
\author[1]{\href{https://openreview.net/profile?id=~Yintianrun_Zhang2}{Yintianrun Zhang}}
\author[1]{\href{https://openreview.net/profile?id=~Quanwei_Zhang1}{Quanwei Zhang}}
\authorbreak
\author[1]{\href{https://openreview.net/profile?id=~Shilong_Li3}{Shilong Li}}
\author[1]{\href{https://openreview.net/profile?id=~Hongyu_Zhang6}{Hongyu Zhang}}
\author[1]{\href{https://openreview.net/profile?id=~Kewei_Zhang2}{Kewei Zhang}}
\author[1]{\href{https://openreview.net/profile?id=~Zhengzhe_Chen1}{Zhengzhe Chen}}
\authorbreak
\author[1]{\href{https://openreview.net/profile?id=~Jiaming_Liu11}{Jiaming Liu}}
\author[1]{\href{https://openreview.net/profile?id=~Leixing_Wang1}{Leixing Wang}}
\author[1]{\href{https://openreview.net/profile?id=~Feixiang_Ruan1}{Feixiang Ruan}}
\author[1]{\href{https://openreview.net/profile?id=~Daquan_Zhou1}{Daquan Zhou}}
\affiliation[1]{Peking University}
\abstract{\input{sec/0_abstract}}
\DeclareRobustCommand{\projectpageicon}{%
  \tikz[baseline=-.5ex,x=1em,y=1em,line width=.35pt]{%
    \draw (0,0) circle (.45);
    \draw (0,0) ellipse (.20 and .45);
    \draw (-.45,0)--(.45,0);
  }%
}
\checkdata[\projectpageicon\hspace{.4em}Project page]{\url{https://dagroup-pku.github.io/ReEmbody.github.io/}.}
\hypersetup{pdftitle={ReEmbody: Cross-Embodiment Robot Learning via Zero-Shot Data Transfer},pdfauthor={Yichen Liu, Guodong Lv, Yintianrun Zhang, Quanwei Zhang, Shilong Li, Hongyu Zhang, Kewei Zhang, Zhengzhe Chen, Jiaming Liu, Leixing Wang, Feixiang Ruan, Daquan Zhou},pdfsubject={Zero-shot data transfer for robot learning on new embodiments}}

\begin{document}
\maketitle
\input{fig/teaser}
\input{sec/1_intro}
\input{sec/2_related}
\input{sec/4_method}
\input{sec/5_experiments}
\FloatBarrier
\input{sec/6_conclusion}

\clearpage
\bibliographystyle{plainnat}
\setlength{\bibhang}{0pt}
\setlength\bibindent{0pt}
\bibliography{references}

\clearpage
\appendix
\setcounter{figure}{0}
\setcounter{table}{0}
\renewcommand{\thefigure}{S\arabic{figure}}
\renewcommand{\thetable}{S\arabic{table}}
\renewcommand{\theHfigure}{S\arabic{figure}}
\renewcommand{\theHtable}{S\arabic{table}}
\input{sec/X_implementation}
\input{sec/X_robotwin_protocol}
\input{sec/X_component_cases}
\input{sec/X_source_replay_pilot}
\input{sec/X_source_execution}
\FloatBarrier
\end{document}

%% file: resources/packages.tex
\usepackage{amsmath}
\usepackage{amssymb}
\usepackage{mathtools}
\usepackage{multirow}
\usepackage{makecell}
\usepackage{tabularx}
\usepackage{enumitem}
\usepackage{wrapfig}
\usepackage{pifont}
\usepackage{url}

\definecolor{RowBlue}{HTML}{E9F2FB}
\definecolor{RowRed}{HTML}{F9EAEA}

\crefname{figure}{Fig.}{Figs.}
\renewcommand{\emph}[1]{\textit{#1}}

%% file: paper_macros.tex
\usepackage{xspace}
\usepackage{array}
\usepackage{float}
\usepackage{needspace}
\floatstyle{ruled}
\newfloat{algorithm}{t}{loa}
\floatname{algorithm}{Algorithm}
\floatstyle{plain}
\AtBeginDocument{\crefname{algorithm}{Alg.}{Algs.}\Crefname{algorithm}{Algorithm}{Algorithms}}

\newcommand{\name}{ReEmbody\xspace}
\newcommand{\cobot}{COBOT-Magic\xspace}
\newcommand{\sone}{Astribot S1\xspace}

\newcommand{\contract}{\Phi}

\newcommand{\render}{\mathcal{R}}

\newlength{\papercolumnwidth}
\definecolor{reblue}{HTML}{2A70E2}
\newcommand{\titlebrand}{\raisebox{-.26em}{\includegraphics[height=1.45em]{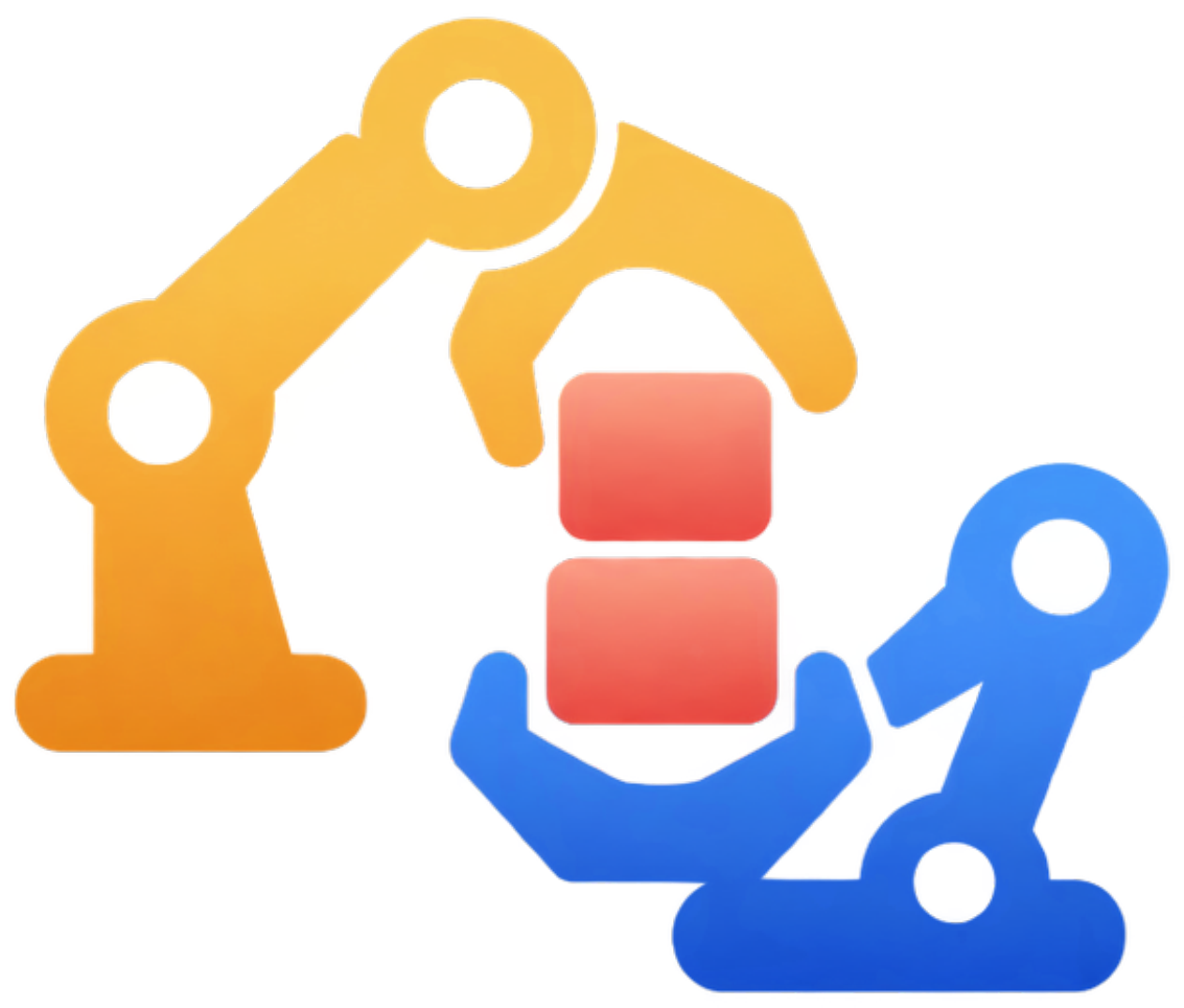}}\hspace{.22em}\textcolor{reblue}{Re}Embody}

%% file: sec/0_abstract.tex
Robot datasets continue to grow, yet a new embodiment can still lack training data for tasks already demonstrated on other robots.
Differences in mechanics, action interfaces, and camera observations limit the transfer of these recordings, creating a gap between the availability of robot data and its usability across embodiments.
We present \name, a framework for zero-shot cross-embodiment data transfer that converts source demonstrations into real-ready training data without collecting task-specific target demonstrations.
To preserve task relations and interaction order across embodiments, \name binds predefined task-family relation contracts to reconstructed source objects and extracts contact and timing evidence through source replay.
These cues guide an LLM agent to develop controllers with target-specific grasps and motions and refine them through measured task and physical feedback.
Accepted executions are rendered in a target workspace model, producing synchronized target-camera observations paired with target actions for policy fine-tuning.
Across three tasks on two differently configured real robots, policies fine-tuned on the transferred data achieve 78.3--85.0\% mean success without further real-world training.
Across 16 RoboTwin~2.0 task--body pairs, \name achieves 67.7\% controller success and 51.8\% learned-policy success, compared with 50.9\% and 33.3\% for our RoboTwin code-generation baseline.

%% file: fig/teaser.tex
% Full-width teaser v17 (2026-12-02), drawn at the text width; builder in fig/source/teaser_paradigm_v17.
% Keep "Conventional retargeting" and "One source demo" / "One for all".
% Controller bars and per-body policy badges report separate evaluations.
\begin{figure}[htbp]
\centering
\includegraphics[width=\linewidth]{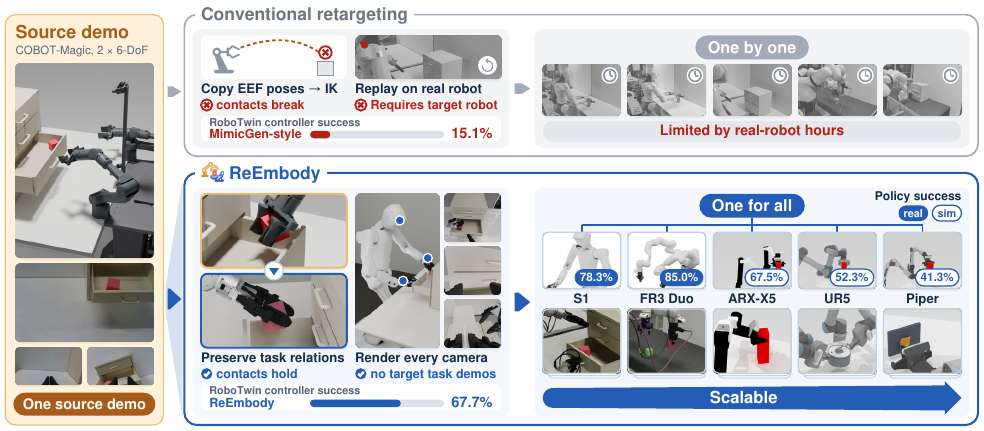}
\captionsetup{hypcap=false}
\caption{\textbf{One source for all with \name.}
Task relations guide target-specific execution, pairing actions with synchronized camera renderings for policy learning without target task demonstrations.
Bars compare RoboTwin controller success for MimicGen-style transfer and \name. Body badges report real or simulated policy success.}
\captionsetup{hypcap=true}
\label{fig:teaser}
\end{figure}

%% file: sec/1_intro.tex
\section{Introduction}
\label{sec:intro}
% Keep five connected paragraphs; detailed hardware and per-cell results remain in Experiments.

\begingroup
\widowpenalty=10000
The growing supply of robot data should make it easier to deploy new robots.
Large datasets~\cite{oxe,droid,agibotworld} and generalist policies~\cite{pi0,pi05,crossformer} have brought demonstrations from multiple platforms into shared training pipelines.
Yet a new embodiment can still lack usable task data even when the same tasks have already been demonstrated elsewhere.
Recorded actions depend on the source robot's mechanics and control interface, while observations reflect its geometry and cameras.
Turning these recordings into training data for another body therefore requires a cross-embodiment conversion.
We study this problem as zero-shot data transfer: constructing target-specific training data from source demonstrations without collecting task demonstrations on the target robot.

Existing cross-embodiment methods transfer information at several levels.
Paired demonstrations provide direct supervision across bodies~\cite{dataanalogies}, while automatic approaches transfer end-effector motion or interaction geometry~\cite{mimicgen,trajbooster,cei,spider}, object trajectories~\cite{im2flow2act,dexmachina}, or policies with aligned observations~\cite{mirage,roviaug,shadow}.
X-Sim uses source object motion to construct simulation rewards~\cite{xsim}, and RoboTwin~2.0 generates task programs through simulation feedback~\cite{robotwin2}.
These approaches offer different routes to transferring task information.
Our focus is the conversion from recorded source interactions to target actions and synchronized target-camera observations for policy learning.
This requires preserving task requirements and useful source interaction cues while finding an execution compatible with the target body.

\clubpenalty=10000
\name preserves task relations and interaction order across embodiments while generating target-specific grasps, motions, and camera observations.
Opening a drawer, placing a block inside, and closing it define an interaction that different robots can realize through different motions.
\name grounds these requirements through predefined relation contracts bound to reconstructed source objects.
Source replay complements the contracts with grasp, contact, and timing evidence that guides target execution.
The resulting representation connects what the task requires with how it was demonstrated, allowing a target controller to seek a physically feasible realization under the new robot's mechanics (\cref{sec:problem}).

We introduce \name, an integrated framework that supplies new embodiments with real-ready training data through zero-shot data transfer (\cref{fig:teaser,fig:pipeline}).
Given source episodes, robot descriptions, and a target workspace model, an LLM agent develops reusable target controllers using relation specifications and source replay evidence.
The agent revises these controllers across scene variations using measured relations, contacts, clearance, and joint-limit margins.
Executions passing task and physical checks provide target actions paired with observations from every target camera, including moving cameras.
The resulting data support target-policy fine-tuning and deployment on the real robot.

We evaluate whether transferred data support learning and deployment on new embodiments, measuring controller execution and learned-policy success separately.
% 2026-11-09: simulation and real-robot results supplied by the user; raw logs not independently verified.
Across three tasks on two differently configured real robots, policies fine-tuned only on generated target data achieve 78.3--85.0\% mean success without further real-world training (\cref{tab:sim_real}).
Across 16 RoboTwin~2.0 task--body pairs~\cite{robotwin2}, \name achieves 67.7\% controller success and 51.8\% learned-policy success, compared with 50.9\% and 33.3\% for our RoboTwin code-generation baseline (\cref{fig:robotwin_synthesis,tab:robotwin_policy}).
Together, these evaluations connect zero-shot data transfer to closed-loop policy deployment, showing how source demonstrations can be converted into training data for new embodiments.
\par
\endgroup

%% file: sec/2_related.tex
\section{Related Work}
\label{sec:related}
\paragraph{Motion and object transfer.}
MimicGen and related generators expand seed data by transforming object-relative motion~\cite{mimicgen,skillmimicgen,dexmimicgen,demogen}.
Retargeting transfers motion or interaction geometry~\cite{trajbooster,cei,robowheel,maniptrans,demobridge}, while object-centric methods transfer object-state trajectories~\cite{im2flow2act,spot,dexmachina,kallakuri2026}.
X-Sim~\cite{xsim} reconstructs human-video scenes, uses tracked object motion as reinforcement-learning rewards, and distills rendered rollouts into a visual policy.
Related systems reuse reconstructed scenes through simulation and rendering~\cite{rebot,r2r2r,re3sim,rialto,real2edit2real}.
AutoRSR~\cite{autorsr} automates reconstruction and alignment, then retargets tracked object motion and augments trajectories.
CBST~\cite{cbst} learns task-level semantic variables through human-video pretraining and robot supervision, selecting contextual dependencies to condition a world-action model.
\name integrates supplied task-family specifications and replayed source contact and timing evidence with target-controller generation under physical constraints.

\paragraph{Visual and policy transfer.}
Generalist policies learn shared representations and embodiment-specific action interfaces from robot data~\cite{oxe,pi05,hpt,crossformer,rdt,xvla}.
Mixing real and generated data broadens policy training distributions~\cite{simrealcotrain,interndata,dreamgen}.
Latent Policy Steering~\cite{lps2025,lps2026} learns optical-flow world models and adapts them using target demonstrations to steer policies.
Particle-based world models~\cite{particlewm} share interaction geometry, whereas LAC-WM~\cite{lacwm} learns a shared latent action space.
Moto~\cite{moto} transfers video motion tokens through action-supervised fine-tuning, and Action-Intent Transfer~\cite{ait} learns explicit and implicit intents shared by human and robot videos.
Mirage~\cite{mirage} and RoVi-Aug~\cite{roviaug} align observations or robot appearance across embodiments.
CRAFT~\cite{craft} combines retargeting with video generation.
\name constructs target actions and synchronized target views, including moving cameras, by executing checked controllers in simulation.

\paragraph{LLM agents for robot data.}
RoboTwin~2.0~\cite{robotwin2} generates task programs through simulation-in-the-loop refinement with hierarchical constraints and execution diagnostics, and supports policy learning with randomized synthetic rollouts.
Other agents generate code or rewards~\cite{gensim,eureka} and reconstruct simulations~\cite{agenticrsr,agenticreal2sim}.
DataFarm~\cite{datafarm} compiles a data request and target-robot calibration episode into checked simulation rollouts, rendered by a video model for real-world policy learning.
DexAgent~\cite{dexagent} converts human videos into executions through a self-evolving skill and verifier library.
Our system passes replayed robot-contact and timing records to a controller-generation agent, with task requirements specified separately by predefined relation templates.

%% file: sec/4_method.tex
\section{Method}
\label{sec:method}
\label{sec:problem}
\begingroup
\widowpenalty=10000

\begin{figure}[!htbp]
\centering
\includegraphics[width=\linewidth]{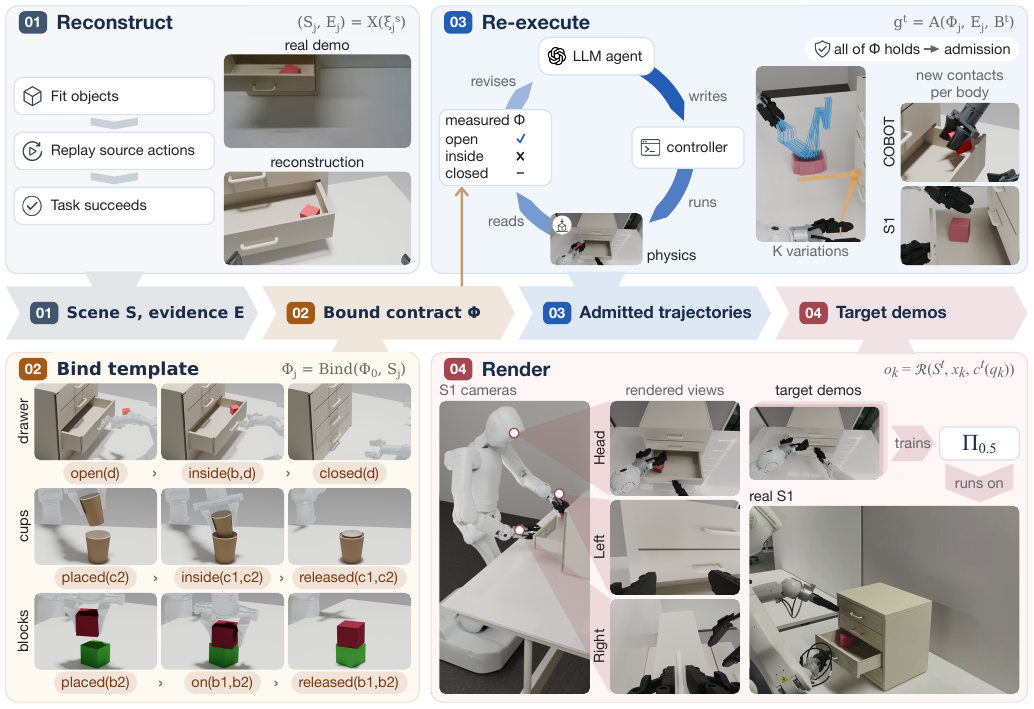}
\caption{\textbf{\name overview.}
A predefined task-family template $\contract_0$ is bound to reconstructed objects as $\contract_j=\operatorname{Bind}(\contract_0,S_j)$; source action replay separately supplies contact and timing evidence $E_j$.
The agent generates a target controller and refines it with measured feedback.
Admitted executions are rendered with synchronized target cameras for policy fine-tuning.}
\label{fig:pipeline}
\end{figure}

\name combines predefined task requirements with source interaction evidence to construct executions for a different body (\cref{fig:pipeline}).
Its inputs are source observations and actions, source and target robot descriptions, a task-family relation template, and a target workspace model.
It outputs target observations and actions for policy fine-tuning, realizing the specified relations through target-feasible contacts and motion.
\Cref{alg:reembody} summarizes source grounding, controller revision, and synchronized rendering.

\subsection{Grounding source interactions}
\label{sec:real2sim}

A source episode $\xi^s_j$ records observations, joint states, and actions.
Known source kinematics provide hand poses; initial views and hand poses at gripper closure fit parametric cups, blocks, and an articulated cabinet.
Action replay in this reconstruction produces object motion through simulated contact, exposing hand--object contacts, grasp/release events, and relative timing as evidence $E_j$.
\input{sec/main_algorithm}

The supplied task-family template $\contract_0$ fixes object roles, predicates, thresholds, event order, and terminal holding windows before controller generation.
Scene binding gives $\contract_j=\operatorname{Bind}(\contract_0,S_j)$ by assigning reconstructed objects to those roles; replay evidence $E_j$ does not define the requirements.
For Drawer, the block starts outside; normalized opening must reach $0.8$ before insertion and remain $\geq0.8$ at insertion.
Final containment allows 2\,mm horizontally and 4/3\,mm below/above the interior; opening stays $\leq0.1$ for the final 0.2\,s, with support contact in $\geq80\%$ of that window.
The block is released throughout the final 1\,s with positional range norm $\leq3$\,mm.
The supplement provides all three frozen contracts.
For cup nesting and block stacking, base placement precedes upper-object support contact, with the base assigned to the left arm and the upper object to the right arm.

Replay provides candidate grasp and contact strategies together with relative timing references.
For a drawer, the observed source handle grasp and hand motion provide an approach reference; target physics tests its feasibility and guides changes to satisfy the required opening and insertion events.
The target controller may change grasp placement, joint trajectories, object paths, and execution duration within the prescribed relations and arm roles.
Event checks retain required intermediate stages even when executions share the same final arrangement, while terminal holding windows require the completed relation to persist.

\subsection{Generating target executions with measured feedback}
\label{sec:agent}

The agent receives the bound contracts, source evidence, target robot description, and execution API.
It generates one controller for a task and target body through the target's inverse kinematics and servo interface.
API queries supply current target object poses; $E_j$ supplies source grasp, contact, and relative timing references.
The contract determines the relations and event order used to check execution.
The controller can revise these choices when source contacts or paths become unreachable or create interference on the target body.

Each candidate runs in physics and returns two complementary forms of feedback.
Relation measurements identify unmet predicates, their margins, and the time at which the required order breaks.
Physical diagnostics report gripper contacts, inter-arm clearance, joint-limit margins, and tracking errors.
These reports distinguish missing task stages from mechanical violations and guide revisions of grasp, motion, and sequence.

An unmet insertion relation identifies the interaction still needed, while a clearance margin constrains the approach.
The next physics execution tests the revised program on the same development scenes.

\label{sec:amplify}
The selected controller is reused across source scenes and variations in object placement, initial arm configuration, head pose, and table height.
Each variation is executed and checked independently.
Admission requires satisfaction of the relation contract and physical constraints, followed by reproduction of the outcome in an independent replay.
Independent replay re-executes logged commands from reset under the same simulator, assets, and evaluator; independence refers to the execution state, not a second physics model.
Trajectory filters additionally screen for missing or repeated grasps, state--action inconsistencies, insufficient arm clearance, and prolonged idle segments; the supplement defines the body-specific state distances and action tests.
These checks screen execution validity and action-label consistency.
Policy evaluation separately measures learned closed-loop behavior.
Rendering converts the admitted traces into observations of the target workspace.

\subsection{Rendering synchronized target observations}
\label{sec:render}

We construct a model of the target workspace from photographs, a walk-around video, and measured dimensions, then render admitted executions with Blender Cycles~\cite{blender}.
The model includes the table, task objects, surrounding geometry, materials, and lighting.
Camera placement uses robot mount geometry, with orientation and unmeasured base poses fitted to table edges and robot silhouettes in reference images.
The workspace is prepared once and reused across tasks and executions.
A new task needs its template, object bindings, and source reconstruction; a new body needs its robot model, control interface, cameras, and controller development.
Another workspace requires geometry, appearance, and camera fitting.
This model connects target simulation to the policy's deployment views.

At each time step, every view uses the admitted robot configuration and object poses.
Head and wrist cameras follow the target kinematic chain, including torso motion, so changing actions and viewpoints remain tied to the same execution.
Episode-wide lighting variation is shared across cameras and time.
The resulting head/wrist observations, states, and action labels have synchronized target appearance and control interfaces.
\par
\endgroup

%% file: sec/main_algorithm.tex
\begin{algorithm}[!htbp]
\caption{\name for one task and target body.}
\label{alg:reembody}
\small
\textbf{Input:} source episodes $\{\xi^s_j\}_{j\le J}$; bodies $B^s,B^t$ with target cameras $c^t$; predefined task-family template $\contract_0$; target workspace $S^t$; development variations $\mathcal V_{\rm dev}$; generation ranges $\mathcal V$; revision budget $R$.\par
\textbf{Output:} admitted target demonstrations $\mathcal D$.\par
\setlength{\tabcolsep}{0pt}
\begin{tabular}{@{}r@{\hspace{4pt}}>{\raggedright\arraybackslash}p{\dimexpr\linewidth-16pt\relax}@{}}
\multicolumn{2}{@{}l}{\emph{Ground the source interaction}}\\
1: & \textbf{for} each source episode $\xi^s_j$ \textbf{do}\\
2: & \quad Fit scene $S_j$; replay source actions with $B^s$.\\
3: & \quad Set $\contract_j\leftarrow\operatorname{Bind}(\contract_0,S_j)$ using object roles.\\
4: & \quad Record grasp, contact, and relative timing evidence $E_j$ from replay.\\
\multicolumn{2}{@{}l}{\emph{Develop a reusable target controller}}\\
5: & Initialize controller $g_0$ and feedback $m_0$.\\
6: & \textbf{for} $r=1,\ldots,R$, while development continues \textbf{do}\\
7: & \quad Generate $g_r$ from $\{\contract_j,E_j\}$, $B^t$, $g_{r-1}$, and $m_{r-1}$.\\
8: & \quad Execute $g_r$ on $\mathcal V_{\rm dev}$.\\
9: & \quad Measure relations, contacts, clearance, joint-limit margins, and tracking errors to obtain $m_r$.\\
10: & Select $g^t$ by development admission.\\
\multicolumn{2}{@{}l}{\emph{Execute, verify, and render}}\\
11: & $\mathcal D\leftarrow\emptyset$.\\
12: & \textbf{for} each scene $S_j$ and variation $v\sim\mathcal V$ \textbf{do}\\
13: & \quad $(x,q,a)\leftarrow g^t(S_j,v)$ in target physics.\\
14: & \quad \textbf{if} relations, physical constraints, independent replay, and trajectory filters pass \textbf{then}\\
15: & \qquad Render $o_t=\render(S^t,x_t,c^t(q_t))$ for every camera and time step.\\
16: & \qquad $\mathcal D\leftarrow\mathcal D\cup\{(o,q,a)\}$.\\
17: & \textbf{return} $\mathcal D$.\\
\end{tabular}
\end{algorithm}

%% file: sec/5_experiments.tex
\section{Experiments}
\label{sec:exp}

\begin{figure}[!htbp]
\centering
\includegraphics[width=\linewidth]{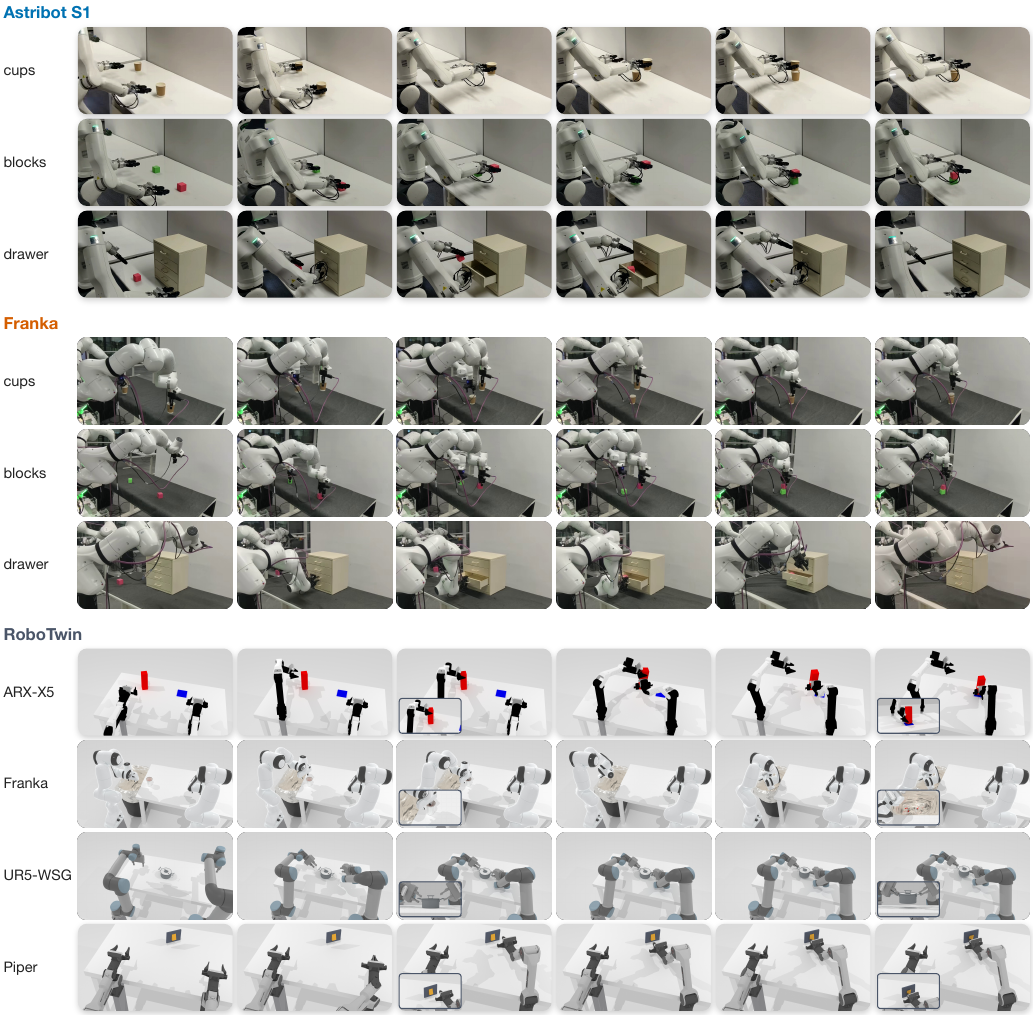}
\caption{\textbf{Interaction stages across embodiments.} Each row shows six chronological frames of task execution on a real robot or a RoboTwin~2.0 target. Insets highlight object interactions.}
\label{fig:real}
\end{figure}

\begin{figure}[!htbp]
\centering
\includegraphics[width=\textwidth]{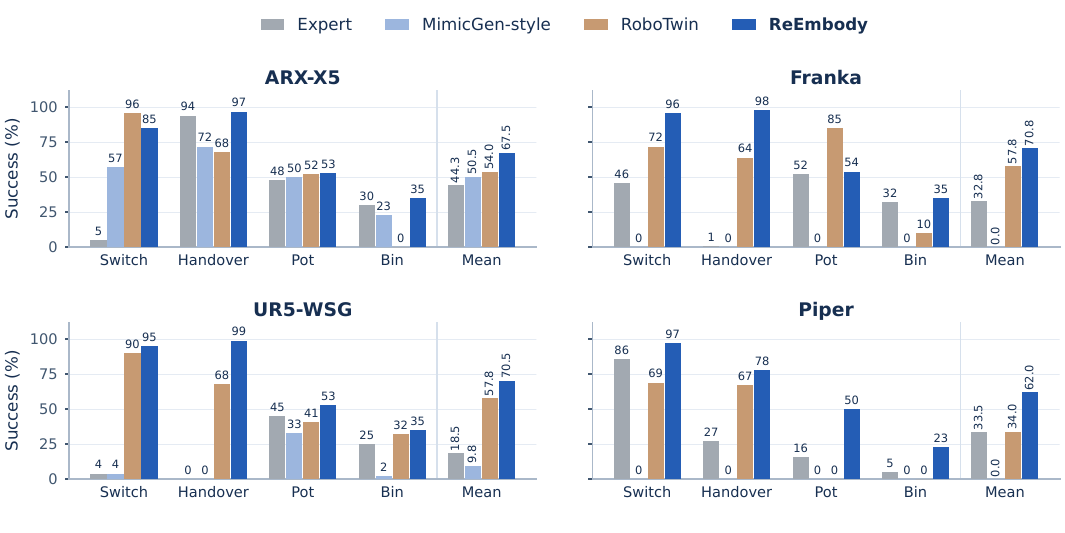}
\caption{\textbf{Cross-embodiment controller success on RoboTwin~2.0 (\%).} Each task--body pair uses 100 held-out seeds; means cover four tasks. RT: RoboTwin code generation. Source inputs and feedback differ between the compared workflows.}
\label{fig:robotwin_synthesis}
\end{figure}

\begin{figure}[!htbp]
\centering
\includegraphics[width=\papercolumnwidth]{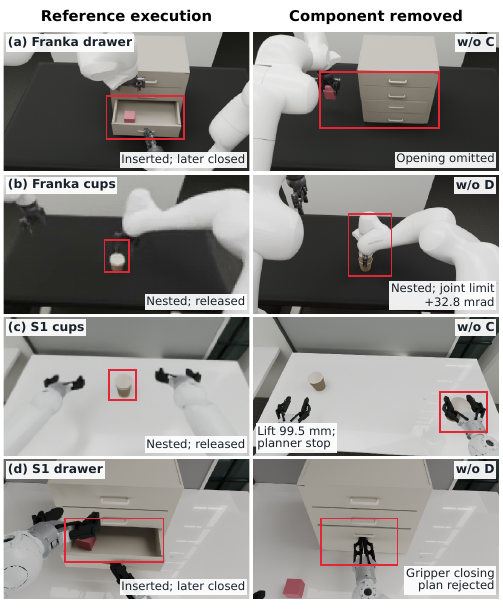}
\caption{\textbf{Qualitative controller-development cases.} Selected traces without the contract and predicate feedback (w/o C), or additional mechanical reports (w/o D), appear beside released successful references. Red boxes highlight object interactions.}
\label{fig:component_cases}
\end{figure}

\subsection{Experimental setup}
\label{sec:exp_setup}

We separately evaluate checked controller execution, policies learned from generated data, and qualitative controller-development cases.

\paragraph{Tasks and embodiments.}
The real-source experiments transfer 150 dual-arm AgileX \cobot demonstrations to Franka and \sone in MuJoCo~\cite{mujoco} and on hardware: 50 each for cup nesting, block stacking, and drawer opening--insertion--closure.
This input count includes reconstruction failures; only admitted target demonstrations enter training.
On RoboTwin~2.0~\cite{robotwin2}, we transfer from \texttt{aloha-agilex} to ARX-X5, Franka, UR5-WSG, and Piper on switch pressing, block handover, pot lifting, and bin emptying.
Of 200 official source episodes (50 per task), 197 pass replay; source-expert recovery adds one, yielding 198 valid episodes.
Source grasps and hand/object tracks provide interaction evidence.
Both real targets have 7-DoF arms; \sone also articulates its waist and head.

\paragraph{Target-body changes.}
\sone's shoulders are approximately 30\,cm apart, compared with 60\,cm on the source, and about 40\,cm higher above the table.
Its grippers use six-joint linkages, and waist motion changes the arm and head-camera poses by about 13\,cm during stacking.
Franka provides a second dual-arm workspace and camera configuration, further changing reachability and inter-arm clearance.

\paragraph{Workflow variants.}
The real-source workflow uses reconstructed scenes and explicit relation contracts with event and holding-window checks.
RoboTwin uses simulated scenes and the official task checker in place of these contracts.
Both workflows generate target-specific actions and camera observations; the real-source study also exercises reconstruction and explicit temporal-relation checks.

\paragraph{Controller generation.}
We develop one reusable controller per task and body, selecting by development admission rate and favoring later revisions on ties.
On RoboTwin, \name and RoboTwin code generation (RT) share GPT-6-Luna, the control API, and a budget of 12 rounds with 20 development layouts per round.
Our RT baseline implementation receives task descriptions and success/error feedback; \name additionally receives source grasps and tracks, physical diagnostic reports, and kinematic previews for Handover and Bin development layouts.
Development layouts are disjoint from evaluation; the supplement provides generation records.

\paragraph{Policy training.}
We fine-tune $\pi_{0.5}$~\cite{pi05} with 50-step action chunks.
MuJoCo and real-hardware models use only \name data, one model per task and body predicting absolute joint targets at 30\,Hz.
RoboTwin uses one model per body and data source across four tasks, predicting relative end-effector poses and normalized gripper openings executed through target IK.
We evaluate the final 20k-step checkpoints and directly transfer a policy trained on the 198 source episodes.
\name and RT each use 174 demonstrations per task on Franka and 171 on UR5-WSG.
\name trajectories additionally pass policy-interface IK replay, with affected controllers revised; RT trajectories are audited without filtering (supplement, IK-replay audit).
\name uses 250 per task on ARX-X5 and Piper; the supplement gives RT counts and training details.

\paragraph{Evaluation.}
MuJoCo policies use online rendering and contract checks on 50 held-out scenes/task sampled from generation ranges.
Real robots use 20 fixed placements/task, in the same order, without further training; intervention or an incomplete stage counts as failure.
RoboTwin uses 100 shared held-out clean-setting seeds per task--body pair and the official checker; unstable scenes count as failures.
Generated controllers and MimicGen-style transfer additionally require logged-command replay in a fresh environment, joint-limit excess $\leq0.01$\,rad, robot--table penetration $\leq1$\,cm, commanded joint speed $\leq0.765$\,rad/s, and no inter-arm contact; target-body experts use only the official checker.
No task-specific target demonstrations are collected.

\begin{table}[!htbp]
\centering
\caption{\textbf{Simulated and real-robot success.} MuJoCo: success (\%) on 50 held-out scenes/task. Real: successes/20 placements/task. All: pooled success (\%). Policies use only synthesized data; deployment requires no further training.}
\label{tab:sim_real}
\small
\setlength{\tabcolsep}{4pt}
% 2026-11-09: user-provided results; raw logs not independently verified.
\begin{tabular}{@{}lcccc@{}}
\toprule
Body & Cups & Blocks & Drawer & All (\%) \\
\midrule
\multicolumn{5}{@{}l}{\textit{MuJoCo: success (\%)}} \\
\midrule
\sone & 80 & 82 & 90 & 84.0 \\
Franka & 84 & 88 & 98 & 90.0 \\
\midrule
\multicolumn{5}{@{}l}{\textit{Real robots: successes / 20}} \\
\midrule
\sone & 14/20 & 15/20 & 18/20 & 78.3 \\
Franka & 16/20 & 16/20 & 19/20 & 85.0 \\
\bottomrule
\end{tabular}
\end{table}

\subsection{Real-world results}
\label{sec:exp_real}

Policies trained only on \name data complete 51 of 60 real trials on Franka and 47 of 60 on \sone, achieving mean success rates of 85.0\% and 78.3\%, respectively (\cref{tab:sim_real}).
The drawer task reaches 19/20 on Franka and 18/20 on \sone, with successful trials completing the full opening--insertion--closure sequence.

The policies complete containment, support, and articulated-object interactions from target-camera views (\cref{fig:real}).
Across the six task--body combinations, they complete 98 of 120 trials using data derived from the same source pool.
Each policy executes body-specific joint commands from its own head and wrist observations.
These deployments exercise the full perception--action interface and show that the generated data support closed-loop control across changes in kinematics, grippers, and camera motion.

\begin{table}[!htbp]
\centering
\caption{\textbf{Policy success on RoboTwin~2.0 (\%).} Final 20k-step checkpoints; 100 held-out seeds per task--body pair. Source: direct source-policy transfer; RT: RoboTwin code generation. Bold marks the highest success for each task and body; unstable seeds count as failures.}
\label{tab:robotwin_policy}
\small
\setlength{\tabcolsep}{4.5pt}
\begin{tabular}{@{}l ccc ccc ccc ccc@{}}
\toprule
& \multicolumn{3}{c}{ARX-X5} & \multicolumn{3}{c}{Franka} & \multicolumn{3}{c}{UR5-WSG} & \multicolumn{3}{c}{Piper} \\
\cmidrule(lr){2-4}\cmidrule(lr){5-7}\cmidrule(lr){8-10}\cmidrule(lr){11-13}
Task & Source & RT & Ours & Source & RT & Ours & Source & RT & Ours & Source & RT & Ours \\
\midrule
% 2026-11-17: author confirmed each previous UR5-WSG Ours task score
% increases by 10 percentage points: 43/58/35/33 -> 53/68/45/43.
\texttt{turn\_switch} & 36 & \textbf{76} & 60 & 11 & 42 & \textbf{65} & 1 & \textbf{55} & 53 & 1 & 61 & \textbf{68} \\
\texttt{handover\_block} & 0 & 59 & \textbf{89} & 0 & 15 & \textbf{22} & 0 & \textbf{76} & 68 & 0 & 37 & \textbf{41} \\
\texttt{lift\_pot} & 0 & 50 & \textbf{87} & 0 & 0 & \textbf{70} & 0 & 19 & \textbf{45} & 0 & 0 & \textbf{52} \\
\texttt{dump\_bin\_bigbin} & 6 & 0 & \textbf{34} & 0 & 17 & \textbf{28} & 0 & 25 & \textbf{43} & 0 & 0 & \textbf{4} \\
\midrule
Mean & 10.5 & 46.3 & \textbf{67.5} & 2.8 & 18.5 & \textbf{46.3} & 0.3 & 43.8 & \textbf{52.3} & 0.3 & 24.5 & \textbf{41.3} \\
\bottomrule
\end{tabular}
\end{table}

\subsection{Simulation results}
\label{sec:exp_policy}
\label{sec:exp_synthesis}

\paragraph{Cross-embodiment controllers.}
We evaluate controller generation against RT, MimicGen-style transfer~\cite{mimicgen}, and target-body expert programs across 16 task--body combinations.
Simulated sources isolate controller transfer from real-scene reconstruction.
\name achieves 67.7\% mean controller success, compared with 50.9\% for RT, 32.3\% for target-body experts, and 15.1\% for MimicGen-style transfer (\cref{fig:robotwin_synthesis}).
It improves over RT by 16.8 percentage points and achieves higher success in 14 of the 16 combinations.
These results compare the complete generation workflows defined in \cref{sec:exp_setup}, combining their respective inputs and revision feedback.
On block handover, \name reaches 98\% on Franka and 99\% on UR5-WSG, while the corresponding target-body experts achieve 1\% and 0\%.

Across the eight Switch and Pot task--body combinations, the median first-round success is 17.5 of 20 development layouts for \name and 2.5 for RT.
These are development results, separate from held-out evaluation.

\paragraph{Learned policies.}
In MuJoCo, policies trained only on \name data achieve 84.0\% mean success on \sone and 90.0\% on Franka (\cref{tab:sim_real}).
Across the 16 RoboTwin task--body combinations, \name policies achieve 51.8\% mean success, compared with 33.3\% for RT (\cref{tab:robotwin_policy}).
The largest body-level improvement is on Franka, from RT's 18.5\% to 46.3\%; ARX-X5 and Piper reach 67.5\% and 41.3\%.
On UR5-WSG, \name achieves 52.3\%, compared with RT's 43.8\%, a gain of 8.5 percentage points.
The generated data yield higher mean policy success on all four bodies.

\paragraph{From controller execution to policy learning.}
Controller and policy measurements assess two stages of data reuse.
For Franka handover, \name reaches 98\% checked controller success and 22\% learned-policy success.
The controller acts on measured simulator state, while the policy predicts actions from target observations.
We therefore evaluate both stages rather than using controller admission as a proxy for policy performance.
The policy results assess the training data produced by each complete workflow, including the IK-replay and controller-revision procedures specified above and detailed in the supplement.

\subsection{Qualitative controller analysis}
\label{sec:exp_analysis}

The w/o C condition removes both the relation contract and predicate feedback; w/o D withholds the additional mechanical reports while retaining physical admission checks.
Both retain the task instruction, source evidence, online sensing, and control API.
Complete task and physical criteria remain required at admission; incompatible native checks provide no admission claim.
\Cref{fig:component_cases} compares selected traces with released successful references from different development histories.

\paragraph{Task relations and execution order.}
Without C, the Franka drawer controller omits opening and stops before block insertion.
On \sone, the cups controller lifts a cup by 99.5\,mm but exhausts its planner-query budget before nesting.
The references complete the required sequences.
These cases illustrate omissions and planning stops relative to specified relations.
Here, C supplies both the required relations and their predicate measurements during controller revision.

\paragraph{Mechanical feasibility and diagnostics.}
Without D, the Franka cups controller achieves nesting but exceeds a passive gripper joint limit by 32.8\,mrad.
On \sone, the drawer controller reaches the handle, but its subsequent gripper-closing plan violates the joint-speed bound and is rejected.
These cases distinguish semantic completion from physical admission: reaching the intended relation or interaction region still requires valid gripper and joint motion.
The supplement provides further cases and records.

The two checks address complementary aspects of an interaction.
C specifies what relations must hold and when, while D measures whether the target body can realize the attempted interaction within its physical bounds.
For instance, nesting establishes the desired cup relation, yet the recorded joint-limit excess still prevents admission.
Separate measurements identify the stage and physical quantity responsible for rejection.

\paragraph{Reusing source experience.}
Task-family contracts retain the required object relations and event order, while source replay records a concrete interaction strategy.
The target controller develops commands for its own kinematics and grippers, and accepted executions are rendered from its camera mounts.
This organization reuses source records and task templates across target bodies while allowing body-specific controller and workspace preparation (\cref{sec:render}).
The supplement specifies the reused assets, preparation steps, data counts, and controller-development records.

%% file: sec/6_conclusion.tex
\section{Conclusion}
\label{sec:conclusion}

We presented \name, a framework for carrying recorded robot experience across embodiments into real-world policy learning.
It combines task-family relation contracts with replayed interaction evidence, develops target controllers through measured feedback, and renders synchronized observations paired with target action labels.
The resulting data align execution, mechanics, and camera observations for the target body.
Across three tasks on two differently configured real robots, policies trained only on these data achieve 78.3--85.0\% mean success without further real-world training.

%% file: sec/X_implementation.tex
% Supplement-only layout; the submitted main-paper layout is untouched.
\ifdefined\confName\else
\twocolumn
\setlength{\parskip}{0pt}
\raggedbottom
\fi
\setlength{\emergencystretch}{1em}
\section{Implementation and evaluation details}
\label{sec:supp_implementation}

\paragraph{Task contracts.}
Each real-source task begins with 50 recorded \cobot demonstrations, including reconstruction failures.
Task-family templates encode the required predicates, tolerances, event order, and holding windows; reconstruction grounds object roles, and replay contributes source actions, contacts, object motion, and timing.
Table~\ref{tab:real_contracts} specifies the frozen evaluator shared by Franka and \sone.
Cups and Blocks assign the base to the left hand and the upper object to the right; nine cup sources instead use one arm for both grasps.
Target controllers choose grasp placement, approach, and motion under these bindings.
Drawer predicates specify opening, insertion, and closure, with controller-defined arm assignment.

\begin{table*}[t]
\centering
\caption{\textbf{Real-source task contracts.} Final relations use the last 0.2\,s; stability and release use the last 1\,s.}
\label{tab:real_contracts}
\small
\setlength{\tabcolsep}{4pt}
\begin{tabular}{@{}p{.08\textwidth}p{.47\textwidth}p{.40\textwidth}@{}}
\toprule
Task & Relations and thresholds & Interaction events \\
\midrule
Cups & Base inside target region (2\,mm horizontal tolerance); nesting radial tolerance 6\,mm, depth $\geq15$\,mm, tilt $\leq15^\circ$, floor penetration $\leq0.5$\,mm. & Each cup lifts $\geq25$\,mm with assigned-hand contact. Base placement with table contact precedes qualifying nested contact. \\
Blocks & Base inside target region (2\,mm tolerance); upper center $\geq5$\,mm inside base footprint; upper bottom within 5\,mm of base top. & Each block lifts $\geq25$\,mm with assigned-hand contact. Base placement with table contact precedes qualifying upper--base support contact. \\
Drawer & Block initially outside and finally inside; horizontal tolerance 2\,mm, lower/upper vertical allowances 4/3\,mm; final normalized opening $\leq0.1$. & Opening reaches 0.8 before first outside-to-inside transition and remains $\geq0.8$ at insertion; closure held for final 0.2\,s. \\
All & Required support contact in $\geq80\%$ of final 0.2\,s; positional range norm $\leq3$\,mm over final 1\,s. & Both hands release task objects throughout final 1\,s. \\
\bottomrule
\end{tabular}
\end{table*}

\paragraph{Physical admission and replay.}
MuJoCo allows at most 3\,mm robot--table penetration and 2\,mrad hinge/2\,mm slide limit excess, without solver warnings.
\sone additionally bounds waist/gripper coupling residuals by 1/2\,mrad.
Franka bounds measured arm speed by 2\,rad/s and target tracking error by 0.3\,rad.
Filters reject missing required grasps or repeated object grasps, inter-arm clearance below 2\,cm, and command-idle segments longer than 1\,s.
Independent replay resets physics and executes the stored commands: Franka checks identical state/contact digests; \sone checks exact rollout arrays and every-step constraint traces.

\paragraph{State--action consistency.}
At 30\,Hz, Franka compares frames more than 1\,s apart with arm differences below 0.05\,rad, gripper-width differences below 5\,mm, and free-object coordinate differences below 1\,cm.
It rejects opposing command-minus-state residuals with norms above 0.004\,rad and cosine below $-0.5$.
Idle spans have every action-coordinate change below $10^{-4}$ for over 1\,s.
\sone compares exported 32-joint states at least 0.5\,s apart: if every coordinate differs by at most $0.5^\circ$, a following 1\,s action-chunk difference above $5^\circ$ is rejected.

\paragraph{Controller selection.}
Controllers are selected by development admission, favoring later revisions on ties.
Historical released development ends when all variations pass or revision stops; RoboTwin stops after three non-improving rounds or 12 rounds.

\paragraph{Policy interfaces and rendering.}
All policies use 50-step action chunks.
Real-source models are task- and body-specific and predict absolute joint targets at 30\,Hz.
RoboTwin uses one four-task model per body and data source, predicts chunk-relative end-effector poses and normalized gripper opening, and executes through target IK.
Source-policy transfer receives target head/wrist RGB and measured poses; world-frame translation offsets are added to query-time poses and relative rotations left-multiply reference orientations.
Opening is clipped to $[0,1]$ and mapped to target gripper limits and couplings; up to 50 commands execute per query, with 15 simulator steps per command.
Admitted episodes use three synchronized $224\times224$ views at 30\,fps, target-mounted cameras, and episode-wide lighting variation; existing robot, object, and workspace assets are reused.

\paragraph{Head-view alignment.}
Workspace fitting improves head-view agreement on both target bodies (Table~\ref{tab:render_real_alignment}).
Each pair uses the same real reference, camera pose, resolution, and scoring region.
Fitting refines \sone workspace geometry and appearance and Franka materials and exposure.
Franka scores the robot-masked workspace and \sone the full frame, using LPIPS-Alex at width 320 and luminance SSIM at the reference resolution.

% Existing measurements: result/render_fidelity_franka_d455_20261104_attempt_01/metrics_part1.json
% SHA256: d422ec8cfddd71fcefcba83752f0f80872924de3e8a3b347eab441acd99b8832
% Franka rows: default/fitted full_frame/masked; real-reference raster 640x480.
% S1 initial: result/sim2-real2/t1_reference_full250_20261016/evaluation/baseline_v1/metrics.json
% Initial is style_preview_v4, before workspace geometry/appearance refinement.
% S1: result/render_real_s1_reference_metrics_20261121_actual01/metrics.json
% SHA256: 1d1ea998ed3b12679ee37cb58c6671a5c20c66e9f3506d94a6e6f4fe3806c773
% S1 fitted: preselected style_review_preview_v5 head_rgbd; full frame 640x360.
\begin{table}[t]
\centering
\caption{\textbf{Head-view agreement before and after workspace fitting.} Both settings use the same real reference for each robot.}
\label{tab:render_real_alignment}
\small
\setlength{\tabcolsep}{6pt}
\begin{tabular}{@{}llrr@{}}
\toprule
Robot & Setting & LPIPS$\downarrow$ & SSIM$\uparrow$ \\
\midrule
Franka & Initial & 0.474 & 0.598 \\
 & Fitted & \textbf{0.379} & \textbf{0.750} \\
\midrule
\sone & Initial & 0.495 & 0.638 \\
 & Fitted & \textbf{0.428} & \textbf{0.663} \\
\bottomrule
\end{tabular}
\end{table}

\paragraph{Evaluation.}
Real policies share 20 marked placements per task; intervention or an incomplete stage is failure.
The 19 successful Franka drawer evaluations complete all stages autonomously.
MuJoCo uses 50 held-out scenes/task; RoboTwin uses seeds 100000--100099 and the official checker, retaining unstable seeds as failures.
Reported RoboTwin policies use the final 20k-step checkpoint.

%% file: sec/X_robotwin_protocol.tex
\section{Reported RoboTwin comparison}
\label{sec:supp_robotwin_protocol}

\paragraph{Inputs and generation.}
The simulated source is \texttt{aloha-agilex}; targets are ARX-X5, Franka, UR5-WSG, and Piper.
Of 200 source episodes (50/task), replay and one expert recovery retain 198.
The compared workflows share GPT-6-Luna, robot API, scene setup, checker code, 20 development layouts/round, and a 12-round cap.
The task-conditioned RT implementation and source-conditioned \name workflow follow the input and feedback settings in the main paper.
The benchmark uses the official RoboTwin task checker.

\paragraph{Admission and policy data.}
Controllers pass task checking and independent command replay, joint-limit excess $\leq0.01$\,rad, table penetration $\leq1$\,cm, commanded speed $\leq0.765$\,rad/s, no inter-arm contact, and one grasp per hand and object.
Target experts use only the official checker.
Policy-interface IK replay additionally requires arm tracking within 3\,cm and $10^\circ$ at every frame.
This check followed initial policy results; five \name cells received further counted revisions, and RT controllers were reselected at the updated round counts.
\name filters IK failures; historical RT retains them (Table~\ref{tab:rt_ik_training_audit}).
The reported controller comparison excludes this IK check.

\begin{table}[t]
\centering
\caption{\textbf{Historical RT data audit.} IK-passing / training episodes; all episodes entered training.}
\label{tab:rt_ik_training_audit}
\small
\setlength{\tabcolsep}{5pt}
\begin{tabular}{@{}lrr@{}}
\toprule
Task & Franka & UR5-WSG \\
\midrule
Switch & 158/174 & 171/171 \\
Handover & 165/174 & 163/171 \\
Pot & 174/174 & 171/171 \\
Bin & 163/174 & 171/171 \\
\midrule
All & 660/696 & 676/684 \\
\bottomrule
\end{tabular}
\end{table}

\paragraph{Training-data output.}
Reported \name/RT training sets contain 174 episodes/task on Franka and 171 on UR5-WSG.
Within the reported generation budget, the configured RT pipeline supplies 250/250/250/0 usable training episodes on ARX-X5 and 250/250/1/0 on Piper, in Switch/Handover/Pot/Bin order; \name supplies 250 per task on both bodies.
Zeros denote tasks for which this RT pipeline produced no usable training episodes.
Production uses 450 layouts/task (432 for Bin).
Unstable Bin scenes remain in the denominator.
These historical results compare complete workflows; Section~\ref{sec:supp_controlled_framework} reports the selected-controller comparison with shared feedback and filters.

%% file: sec/X_component_cases.tex
\section[Additional controller-development cases]{Additional\\controller-development cases}
\label{sec:supp_component_cases}

\begin{figure*}[t]
\centering
\includegraphics[width=.47\textwidth]{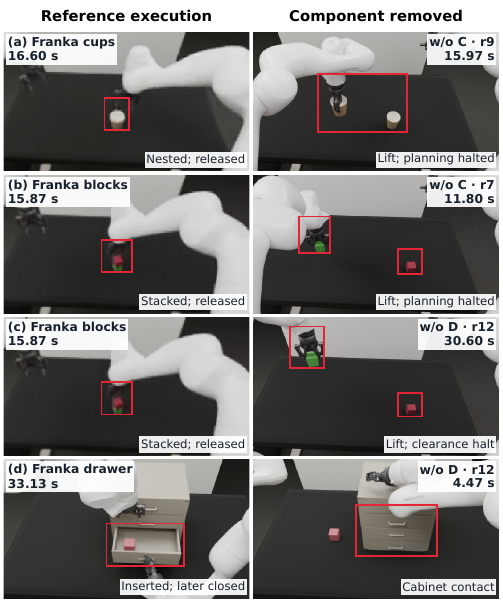}\hfill
\includegraphics[width=.47\textwidth]{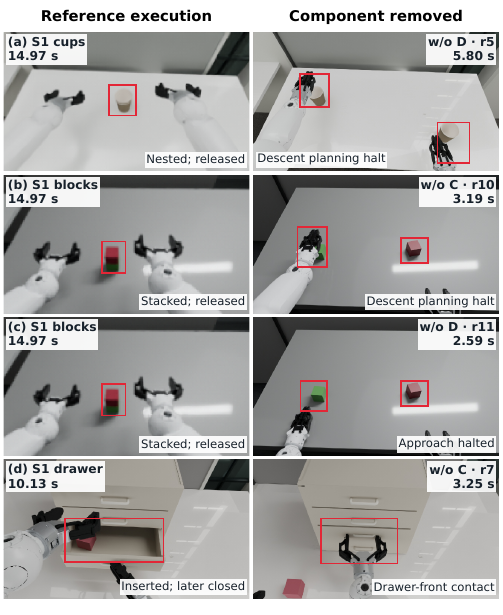}
\caption{\textbf{Additional component cases on Franka (left) and S1 (right).} C: relation contract; D: physical diagnostics. Removal traces are paired with released successful references. Time is simulation time; $r$ is the generation slot.}
\label{fig:component_franka_supp}
\label{fig:component_s1_supp}
\end{figure*}

\paragraph{Additional cases.}
Supplementary cases cover Cups, Blocks, and Drawer on Franka and \sone.
Removing C withholds the contract and predicate feedback; removing D withholds additional mechanical reports while retaining admission checks.
Component-removal traces appear beside released reference executions, following the main paper's qualitative case format.
The panels highlight task progression and physical constraint violations; the selected-controller replay ablations follow in Section~\ref{sec:supp_controlled_framework}.

\paragraph{Observed failures.}
Franka w/o C Drawer omits opening and stops before insertion; its stacking traces infer ordering but stop during planning.
S1 w/o C Cups lifts 99.5\,mm before exhausting its planner budget.
Franka w/o D Cups achieves nesting but exceeds a passive gripper limit by 32.8\,mrad; S1 Drawer reaches the handle but its closing plan violates the joint-speed bound.

\paragraph{Case visualization.}
Images reuse recorded states and existing assets; Franka Drawer is rerendered from its recorded state through the original head camera.

%% file: sec/X_source_replay_pilot.tex
% Earlier replay-packet pilot and multi-history analyses are retained in the
% repository history. The compiled supplement reports selected-controller
% ablations in X_source_execution.tex.

%% file: sec/X_source_execution.tex
\section{Selected-controller replay ablations}
\label{sec:supp_source_execution}
\label{sec:supp_controlled_framework}

\input{sec/X_controlled_experiments}

\noindent\begin{minipage}{\columnwidth}
\centering
\captionof{table}{\textbf{Franka Pot replay ablation.} T/A: task/admission (\%). Policy: success (\%).}
\label{tab:fair_rt_framework}
\footnotesize
\setlength{\tabcolsep}{3pt}
\begin{tabular}{@{}lcccc@{}}
\toprule
Condition & T/A (\%) & Production & $N$ & Policy (\%) \\
\midrule
RT+ & 28 / 28 & 249/450 & 150 & 0 \\
Full & \textbf{63 / 63} & \textbf{435/450} & 150 & \textbf{46} \\
\bottomrule
\end{tabular}
\end{minipage}

\paragraph{Fair RoboTwin comparison.}
With shared diagnostics, previews, and filters, Full improves Pot admission from $28\%$ to $63\%$ (Table~\ref{tab:fair_rt_framework}).
Using matched 150-episode datasets, its policy achieves $46\%$ versus $0\%$ for RT+.

\noindent\begin{minipage}{\columnwidth}
\centering
\captionof{table}{\textbf{Franka Blocks replay ablation.} T/A: task/full admission on 100 held-out layouts. Policy: physical-success mean $\pm$ SD (\%).}
\label{tab:source_execution}
\label{tab:source_execution_best}
\label{tab:real_replay_framework}
\footnotesize
\setlength{\tabcolsep}{3pt}
\begin{tabular}{@{}lcccc@{}}
\toprule
Condition & T/A (\%) & Production & $N$ & \makecell{Policy (\%)\\mean $\pm$ SD} \\
\midrule
Full & \textbf{91 / 75} & \textbf{406/500} & 150 & $\mathbf{21.3\pm8.1}$ \\
Without & 89 / 57 & 307/500 & 150 & \makecell{$\mu\in[4.6,5.4]$\\$\mathrm{SD}\in[0.5,1.2]$} \\
\bottomrule
\end{tabular}
\end{minipage}

\paragraph{Real-source dynamic-replay ablation.}
For real \cobot Blocks transfer to dual-arm Franka, Full receives the dynamic execution packet from four source episodes (0/17/32/49; 53 anchor frames); Without omits the packet and replay access.
Full improves held-out admission by 18 percentage points and production yield by 19.8 points, with higher policy success from matched training sets (Table~\ref{tab:real_replay_framework}).

%% file: sec/X_controlled_experiments.tex
\paragraph{Shared protocol.}
Conditions share GPT-6-Luna, static scenes/source conventions, task specifications, target API, diagnostics, observations, previews, and admission/replay checks.
Pot uses one 12-slot history per condition; Blocks uses five, with 20 common development layouts per slot and errors consuming slots.
Select by development admission, favoring later revisions then lower history indices on ties.
Each pair shares 100 held-out layouts and 450 Pot or 500 Blocks production layouts, disjoint from development.
Policies use 150 jointly admitted layouts in frozen order, identical initialization, and final 20k-step checkpoints, evaluated on 100 common layouts.